%% file: main.tex
\documentclass[10pt,twocolumn,letterpaper]{article}

\usepackage[pagenumbers]{cvpr} %
\input{preamble}

\definecolor{cvprblue}{rgb}{0.21,0.49,0.74}
\usepackage[pagebackref,breaklinks,colorlinks,allcolors=cvprblue]{hyperref}

\def\confName{CVPR}
\def\confYear{2027}

\author{Christopher Thirgood, Simon Hadfield\\
{\tt\small \{c.thirgood, s.hadfield\}@surrey.ac.uk}}

\title{HyperSense-GS: Sensor-Aware Spectral–Angular Gaussian Splatting for Hyperspectral Novel View Synthesis}

\begin{document}
\twocolumn[{%
\renewcommand\twocolumn[1][]{#1}%
\maketitle
    \captionsetup{type=figure}
    \includegraphics[width=\textwidth]{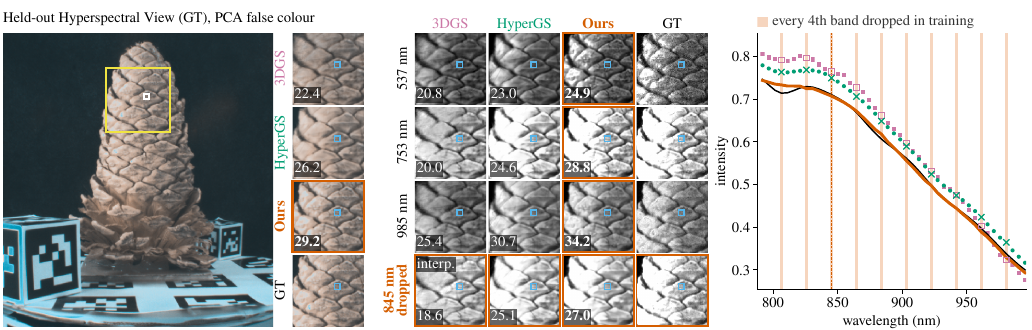}
    \centering
    \vspace{-5mm}
    \hfill\caption{\textbf{Rendering bands never seen in training.} 
    Each Gaussian stores a continuous spectrum, so our field renders wavelengths dropped from training. 
    Fits drop every fourth band, and 3DGS is interpolated from its neighbouring bands. 
    } 
    \label{fig:teaser}
    \hfill \vspace{0mm}
}]

\input{sec/0_abstract}
\input{sec/1_intro}
\input{sec/2_related}
\input{sec/3_method}
\input{sec/5_results}
\input{sec/6_conclusion}

{
    \small
    \bibliographystyle{ieeenat_fullname}
    \bibliography{main}
}

\end{document}

%% file: preamble.tex
\usepackage{cuted} %

\usepackage{currfile} %
\usepackage{tikz}
\usetikzlibrary{arrows.meta,positioning,calc}

\usepackage{caption} %
\usepackage{colortbl}
\definecolor{scorefirst}{HTML}{F4B7B2}
\definecolor{scoresecond}{HTML}{F8D2A5}
\definecolor{scorethird}{HTML}{FFF0AE}
\newcommand{\rankfirst}[1]{\cellcolor{scorefirst}\textbf{#1}}
\newcommand{\ranksecond}[1]{\cellcolor{scoresecond}#1}
\newcommand{\rankthird}[1]{\cellcolor{scorethird}#1}

%% file: sec/0_abstract.tex
\begin{abstract}
Hyperspectral novel view synthesis must preserve spatial detail and
view-dependent spectral signatures despite wavelength-dependent sensor
effects.
Existing approaches emphasize latent compression or material dictionaries,
but cannot distinguish measurement artifacts from scene errors, which can
distort spectra and misdirect where Gaussians are added.
We present HyperSense-GS, a sensor-aware Gaussian framework that jointly
fits spectral scene appearance and a learned model of the camera response.
Each Gaussian decodes a continuous spectrum from view-independent and
directional bases, with a shared angular deformation across wavelengths.
An anchored observation model maps scene spectra to measurements through
learned spectral, radiometric and spatial response.
Reliability-weighted spectral errors and boundary support guide Gaussian
growth, and a spectral--spatial transformer predicts amplitude-limited
image corrections.
On BaySpec and Surface Optics scenes, HyperSense-GS ranks first on every
metric, improving object-region PSNR over the strongest baseline by 1.63 and
1.04\,dB and lowering cosine-SAM by 11\% and 17\%.
\end{abstract}

%% file: sec/1_intro.tex
\section{Introduction}
\label{sec:intro}

Hyperspectral novel view synthesis aims to reconstruct how a scene appears across both viewpoint and wavelength.
The goal is not only to produce plausible images, but also to preserve 
spectral signatures useful for 
material analysis and inspection~\cite{chen2024hsnerf,unmixnerf}.
Existing approaches make this high-dimensional problem tractable through 
latent spectral 
representations or material-based decomposition~\cite{thirgood2025hypergs,unmixnerf}.
However, these representation strategies do not distinguish whether reconstruction errors originate from scene inaccuracies or wavelength-dependent measurement and calibration effects.

This distinction matters when fitting real hyperspectral captures, which exhibit a wide range of challenges not generally encountered in RGB computer-vision and robotics~\cite{thirgood2023raspectloc}.
A poorly reconstructed object boundary may indicate missing scene detail, 
but it may also reflect wavelength-dependent sensor blur or noise.
Likewise, a large spectral error may arise from genuine appearance 
differences or from low sensitivity and clipping.
If the scene must explain all of these effects through geometry alone, significant 
capacity may be wasted modelling artifacts rather useful detail, and these modelled artifacts may render poorly to novel views.
Pre-calibration mitigates these effects but is costly, and they vary with conditions such as temperature, even within a single capture.
We instead avoid relying on calibration by modelling the residual camera response jointly with the scene.

We therefore introduce HyperSense-GS, which jointly fits a spectral Gaussian scene and a constrained camera model so that both image fitting and scene refinement account for the observations.
To achieve this efficiently we share spectral and angular structure across wavelengths, keeping the Gaussian field compact while evaluating continuous spectra before compositing.

Improving a rendered image and improving its underlying 3D representation are not equivalent.
We therefore distinguish persistent scene refinement from residual image correction.
Reliability-weighted spectral residuals and spatial support guide Gaussian growth, while decoder-aware residual children target persistent detail without replacing established primitives.
A spectral--spatial corrector conditioned on rendered depth and surface-normal maps and adapted from a lightweight transformer~\cite{lsst2026} instead predicts amplitude-limited corrections to the rendered image without adding Gaussians.
For sparse captures, its correction demand also guides primitive dropout, connecting image refinement to regularization of persistent 3D support.

Our main contributions are as follows.
\begin{itemize}
\item To account for residual camera effects during scene fitting, we jointly learn an anchored forward observation model with the spectral field.
\item To represent spectral and directional appearance compactly, we combine a continuous Gaussian-bound spectral field with a nonlinear anisotropic direction warp shared across wavelengths.
\item To allocate scene capacity to persistent detail, we guide Gaussian growth with reliability-weighted spectral and spatial evidence and initialize new primitives through the spectral decoder.
\item To correct remaining image errors, we use an amplitude-limited spectral--spatial corrector that also guides primitive regularization in sparse captures.
\end{itemize}

%% file: sec/2_related.tex
\section{Related work}
\label{sec:related}

\subsection{Spectral representations and appearance}
Spectral NeRFs~\cite{poggi2022xnerf,chen2024hsnerf} model cross-sensor~\cite{thirgood2026tides, thirgood2026legatogs} or continuous-wavelength appearance, while UnMix-NeRF~\cite{unmixnerf} combines endmember mixtures with a separate specular field.

Among Gaussian methods, MSGS~\cite{zheng2026msgs} stores separate SH coefficients for each band (tying appearance to the sampled wavelengths) while DD-HGS~\cite{narayanan2025hsgs} adds wavelength-conditioned coefficient offsets.
MS-Splatting~\cite{meyer2025mssplatting} decodes per-Gaussian spectral features, whereas BRF-GS~\cite{yao2026brfgs} uses hybrid reflectance kernels.
HyperGS~\cite{thirgood2025hypergs} blends latent features before a nonlinear decoder, which differs from blending decoded spectra~\cite{thirgood2026hydra, thirgood2026featureslam}, whereas we evaluate a continuous spectrum on each Gaussian before compositing.

Alongside spectral variation, Gaussian appearance models must capture changes with viewing direction.
Low-degree spherical harmonics (SH)~\cite{kerbl20233dgs} have limited capacity for sharp directional changes, but increasing their degree adds coefficients across wavelengths.
Alternatives include anisotropic spherical Gaussians~\cite{yang2024specgaussian}, spherical Gabor lobes~\cite{miazga2026beyond} and direction-conditioned neural decoding~\cite{hahlbohm2026}.
Our nonlinear anisotropic direction warp instead extends the expressivity of a fixed-degree SH basis, sharing the warp across wavelengths.

\subsection{Measurement-aware reconstruction}
Spec-NeRF~\cite{li2022specnerf} jointly learns spectral sensitivity and radiance from filtered RGB captures, while PPISP~\cite{deutsch2026ppisp} compensates camera and capture-dependent RGB photometric effects.
CoCoGaussian~\cite{lee2025cocogaussian} models depth-dependent RGB defocus, and hyperspectral restoration addresses wavelength-dependent blur and point spread functions~\cite{li2025wavelengthdepth,zabic2025psf}.
We fit residual spectral, radiometric and spatial response through an anchored HSI observation model, with measurement reliability also modulating Gaussian growth.

Prior controllers use gradients, reconstruction contribution and spatial support~\cite{fastgs,pixelgs,zhou2026gdags,gs_lpm}, while HyperGS and MS-Splatting introduce spectral-aware allocation~\cite{thirgood2025hypergs,meyer2025mssplatting}.
Our controller couples reliable spectral evidence with multiview support to decide which residuals warrant growth and where capacity belongs.
Retained-parent residual births~\cite{resgs} are initialized through the active spectral decoder, connecting spatial allocation to the spectrum represented by each child.

As a final correction stage, DD-HGS jointly trains a diffusion denoiser~\cite{narayanan2025hsgs} with their GS model.
We employ a similar corrector, but instead use grouped spectral attention adapted from LSST~\cite{lsst2026}, conditioned on rendered spectra, depth and surface-normal maps.

%% file: sec/3_method.tex
\section{Method}
\label{sec:method}
Hyperspectral reconstruction must explain view-dependent scene appearance without treating measurement effects as scene detail.
HyperSense-GS jointly models both, using measurement-aware evidence to guide fitting and Gaussian growth.
We predict the measured $C$-band cube $\mathbf Y_\pi$ in three stages, separating scene appearance, camera response and image correction.

To model scene appearance independently of camera effects, we first render the spectral Gaussian field $\mathcal G$ from camera $\pi$ as
\begin{equation}
\mathbf{I}_{\mathrm{s}} = \mathcal P\big[\mathcal{R}(\mathcal{G},\pi)+\omega\mathcal{H}_\phi(\mathcal{D}_\pi,\pi)\big],
\label{eq:scene_appearance}
\end{equation}
where $\mathcal R$ composites the Gaussian spectra, while the network $\mathcal H_\phi$, weighted by $\omega$, represents appearance beyond the per-Gaussian coefficients.
Its inputs $\mathcal D_\pi$ include depth and surface-normal maps rendered from the same Gaussians, providing geometric context.
The operator $\mathcal P$ clips the summed appearance to $[0,1]$ when $\mathcal H_\phi$ is enabled and is the identity otherwise.

To compare this scene prediction with sensor measurements, we then account for residual spectral, radiometric and spatial camera response:
\begin{equation}
\hat{\mathbf{I}}_{\mathrm{obs}} = \mathcal{S}_\theta(\mathbf{I}_{\mathrm{s}}).
\label{eq:core_measurement}
\end{equation}
The learned observation model $\mathcal S_\theta$ produces the core prediction $\hat{\mathbf I}_{\mathrm{obs}}$, with constraints that limit ambiguity between scene appearance and camera effects (\cref{sec:sensor}).

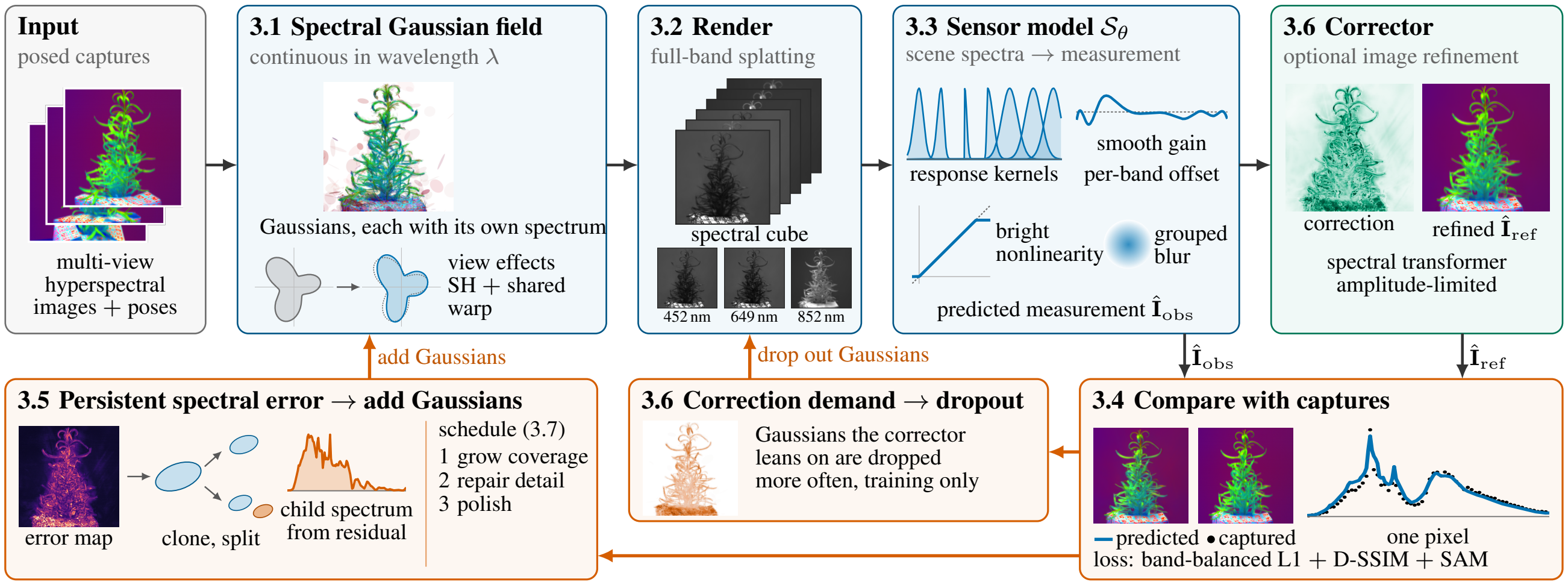
\begin{figure*}[t]
\centering
\providecommand{\ovdir}{fig/overview_v3}
\input{fig/method_overview_v3e}
\caption{\textbf{HyperSense-GS overview.} The forward path (top, black arrows) renders a spectral Gaussian field, maps the scene spectra through a learned sensor model to a predicted measurement and optionally refines it with a corrector. Only this path runs at test time. Training (bottom, orange) compares predictions with the captures under a band-balanced loss, adds Gaussians where spectral error persists and, for sparse captures, drops out Gaussians that rely on the corrector. Thumbnails and curves come from the trained Rosemary model.}
\label{fig:overview}
\end{figure*}

Finally, to reduce remaining image errors without adding Gaussians, an optional corrector adjusts the core prediction using the rendered depth and normal maps:
\begin{equation}
\hat{\mathbf{I}}_{\mathrm{ref}} = \mathrm{clip}_{[0,1]}\big[\hat{\mathbf{I}}_{\mathrm{obs}}+\gamma_t\Delta_\psi(\hat{\mathbf{I}}_{\mathrm{obs}},\mathcal D_\pi)\big].
\label{eq:forward}
\end{equation}
The network $\Delta_\psi$ predicts bounded image corrections, and $\gamma_t$ gradually increases their contribution during training.
We evaluate core and corrected outputs separately because image correction need not improve the underlying field.
During training, differences between the core prediction $\hat{\mathbf I}_{\mathrm{obs}}$ and measurements $\mathbf Y_\pi$ reveal errors in spectral intensity, spectral shape and image boundaries. Reliable errors supported across views identify where to add Gaussians (\cref{sec:topology}).
The magnitude of the adjustment from core to corrected output measures \emph{correction demand}: after accounting for noise, it identifies Gaussians that repeatedly rely on image correction and are therefore dropped more often during sparse-view training (\cref{sec:lsst}).
\Cref{fig:overview} summarizes these paths, which will be detailed below.

\subsection{Spectral--angular Gaussian field}
\label{sec:rep}

Each Gaussian $n$ has position, covariance and opacity as in 3DGS~\cite{kerbl20233dgs}.
Wavelength-dependent view effects are represented through spherical harmonics,
\begin{equation}
\widetilde{L}_n(b, \mathbf{d}) = \sum_{\ell=0}^{L}\sum_{m=-\ell}^{\ell} c_{n,\ell m}(b)\, Y_{\ell m}(\mathbf{d}),
\label{eq:sh}
\end{equation}
where $c_{n,\ell m}(b)$ are coefficients for band $b$, $Y_{\ell m}$ are SH functions of unit direction $\mathbf d$, and $L$ is the maximum degree.
Nonnegative radiance follows as $L_n = \max(0,\widetilde{L}_n + b_{\mathrm{SH}})$, where $b_{\mathrm{SH}}$ is the conventional SH offset.
Alpha compositing mixes decoded spectra directly. This is in contrast to some prior works, which composite in the latent space and then decode the result.

\textbf{Continuous low-rank spectra.}
\label{sec:lowrank}
Storing SH coefficients independently for every band uses separate parameters even where spectral variation is shared.
Instead, we store compact codes for each Gaussian that weight shared spectral basis functions, separately for view-independent and directional appearance:
\begin{align}
c_{n,00}(b) &= \mathbf{z}_n^{\top}\mathbf{B}_{\mathrm{dc}}(\lambda_b) + \beta_{\mathrm{dc}}(\lambda_b),\\
c_{n,\ell m}(b) &= \mathbf{y}_{n,\ell m}^{\top}\mathbf{B}_{\mathrm{rest}}(\lambda_b) + \beta_{\mathrm{rest}}(\lambda_b),\quad \ell \ge 1,
\end{align}
where $\mathbf z_n\in\mathbb R^D$ encodes view-independent appearance, and $\mathbf y_{n,\ell m}\in\mathbb R^k$ encodes each directional SH component.
The bases $\mathbf B$ and biases $\beta$ are shared across Gaussians and evaluated at band wavelength $\lambda_b$.
We construct each basis as $\mathbf B(\lambda)=\mathbf W\boldsymbol\phi(\lambda)$, combining sinusoidal and adaptive Gaussian radial features through learned weights $\mathbf W$ to capture broad and localized spectral variation.
Each Gaussian thus stores $k$ values per directional component rather than $C$ band values, reducing directional storage complexity from $KC$ to $Kk$, with $K=(L+1)^2-1$.

\textbf{Shared nonlinear angular warp.}
\label{sec:warp}
To capture sharper and anisotropic directional variation without adding SH components, we learn a smooth deformation of the angular basis.
This changes how appearance varies with viewing direction while leaving camera rays and scene geometry unchanged.
We evaluate the SH basis at the transformed direction
\begin{equation}
T_n(\mathbf{d}) = \frac{\mathbf{A}_n\mathbf{d}}{\|\mathbf{A}_n\mathbf{d}\|},\qquad
\mathbf{A}_n = \mathbf{R}_n^{\mathrm{ang}}\,\operatorname{diag}\!\big(e^{\boldsymbol{\ell}_n}\big)\,(\mathbf{R}_n^{\mathrm{ang}})^{\top},
\label{eq:angularwarp}
\end{equation}
where $\mathbf R_n^{\mathrm{ang}}$ is a learned angular frame and $\boldsymbol\ell_n=\eta\mathbf u_n/\sqrt{1+\|\mathbf u_n\|^2}$ bounds log-stretches by $\eta$, with $\mathbf u_n=(u_{n1},u_{n2},-u_{n1}-u_{n2})$.
Evaluating \cref{eq:sh} at $T_n(\mathbf d)$ recovers standard SH at zero stretch.
Unlike a rotation, this deformation can represent angular functions that ordinary SH of the same degree cannot express.
It is shared across wavelengths while coefficients retain distinct directional spectra.

\subsection{Spectral rendering with depth and normals}
\label{sec:rendering}

The renderer supplies spectra, opacity, depth and surface-normal maps using RaDe-GS ray--plane geometry~\cite{zhang2024radegs}.
These depth and normal maps are network inputs only. No geometric loss is applied, so the Gaussians are fitted to the hyperspectral measurements alone, as in the baselines.
Camera-derived covariance filtering with opacity compensation~\cite{yu2024mipsplatting} limits sub-measurement footprints separately from observation blur.

To capture spectral variation beyond the per-Gaussian coefficients, the shared network $\mathcal H_\phi$ uses viewing direction and the rendered maps and Gaussian features collected in $\mathcal D_\pi$.
At each pixel, it predicts a scalar gate logit $s_\phi$ and $C$ spectral residual logits $\mathbf r_\phi$, giving
\begin{equation}
\mathcal H_\phi(\mathcal D_\pi,\pi)
= a_{\mathcal H}\operatorname{sigmoid}(s_\phi)\tanh(\mathbf r_\phi).
\label{eq:appearance_residual}
\end{equation}
The gate controls residual strength, while $a_{\mathcal H}$ bounds each band's adjustment.
The weighted residual $\omega\mathcal H_\phi$ is added to the Gaussian render in \cref{eq:scene_appearance} and starts near zero.
It changes scene appearance before the observation model $\mathcal S_\theta$ below; the image corrector $\Delta_\psi$ instead adjusts its output.
Feature and network details are in the supplement.

\subsection{Observation model}
\label{sec:sensor}

Rather than fitting scene spectra to the measurements directly, we predict their transformation into measurements,
\begin{equation}
\mathcal{S}_\theta(\mathbf{I}_{\mathrm{s}}) = \mathcal{B}_\theta\!\left(\mathrm{clip}_{[0,1]}[f_\theta(\mathbf t_\theta)]\right),
\label{eq:sensor}
\end{equation}
where $\mathbf t_\theta=\mathbf g_\theta\odot(\mathbf A_\theta\mathbf I_{\mathrm s})+\mathbf o_\theta$ combines response $\mathbf A_\theta$, gain $\mathbf g_\theta$ and offset $\mathbf o_\theta$, $f_\theta$ adjusts radiometry and $\mathcal B_\theta$ applies grouped spatial blur.
We interpolate spectra onto a finer wavelength grid using $\mathbf P$, then average them into sensor bands using normalized response weights $\mathbf R_\theta$.
The combined spectral response $\mathbf A_\theta$ is therefore
\begin{equation}
\mathbf A_\theta=\mathbf R_\theta\mathbf P,\qquad
\mathbf P=\boldsymbol\Phi_Q\boldsymbol\Phi_C^+,\qquad
R_{bj}=\frac{k_{bj}}{\sum_l k_{bl}},
\label{eq:response_factorization}
\end{equation}
where $\mathbf P$ is a spline interpolation matrix, $\boldsymbol\Phi_C,\boldsymbol\Phi_Q$ sample its basis at $C$ measured and $Q$ fine-grid wavelengths, ${}^+$ denotes the pseudoinverse, and $k_{bj}$ samples a nonnegative asymmetric Gaussian for band $b$ at index $j$.
Normalizing each kernel to sum to one separates spectral averaging from the sensitivity modelled by $\mathbf g_\theta$.
To adjust bright measurements without moving the endpoints, we use $f_b(u)=u+q_b x^{p_{\mathrm{bright}}}(1-x)$, where $x=\mathrm{clip}_{[0,1]}(u)$, $q_b$ is a bounded bandwise amplitude and $p_{\mathrm{bright}}$ controls concentration toward bright intensities.
The observation-model parameters describe effective residual calibration, not uniquely identified physical response.
The post-response clip bounds measurements, distinct from the scene-range guard $\mathcal P$.

An optional depth-dependent PSF variant is also evaluated separately in the supplement.

\subsection{Measurement-balanced objective}
\label{sec:training}

Low-sensitivity bands receive weak absolute-error supervision, yet their noise can distort spectral objectives.
We supervise $\mathbf J=\hat{\mathbf I}_{\mathrm{obs}}$ for core training and $\mathbf J=\hat{\mathbf I}_{\mathrm{ref}}$ when correction is enabled.

We balance their fitting pressure by giving dim bands more weight, while reducing the influence of unreliable bands:
\begin{equation}
w=\mathcal{N}\!\left(\mathrm{clip}_{[w_{\min},w_{\max}]}\big[1+\alpha_w\big(\mathcal{N}(r/E)-1\big)\big]\right),
\label{eq:bandbalance}
\end{equation}
where $E_b$ measures target intensity as root-mean-square over pixels covered by the rendered Gaussians, with a positive minimum to avoid division by zero, and $r_b$ is a fixed band-reliability score.
The operator $\mathcal N(x)=x/\operatorname{mean}_b x_b$ sets the mean weight to one, $\alpha_w$ controls balancing strength, and $w_{\min},w_{\max}$ limit extreme weights.

Saturated measurements do not reveal the true intensity.
Therefore, for targets at or above $\tau_{\mathrm{sat}}$, we downweight the error against the recorded value and add $[\tau_h-J_{bp}]_+=\max(\tau_h-J_{bp},0)$, penalizing predictions below a chosen lower bound $\tau_h$, where $b,p$ index bands and pixels.

Simple intensity error is not nuanced enough to preserve structure or spectral shape in these complex settings, so we combine complementary losses,
\begin{equation}
\begin{aligned}
\mathcal L_{\mathrm{data}}(\mathbf J)={}&(1-\lambda_d(t))\mathcal L_{1,w}^{\mathrm{sat}}(\mathbf J)
 +\lambda_d(t)\mathcal L_{\mathrm{D\text{-}SSIM}}(\mathbf J)\\
&+\lambda_s(t)\mathcal L_{\mathrm{SAM}}(\mathbf J)+\mathcal L_{\mathrm{aux}},
\end{aligned}
\end{equation}
where $\mathcal L_{1,w}^{\mathrm{sat}}$ is weighted censored L1, $\lambda_d(t)$ mixes it with per-band D-SSIM, $\lambda_s(t)$ weights cosine-SAM and $\mathcal L_{\mathrm{aux}}$ collects the hinge, regional and pre-observation image-edge terms~\cite{li2025vags}.
Cosine-SAM measures spectral-shape disagreement by averaging $1-\cos(\mathbf J_p,\mathbf Y_{\pi,p})$ over pixels selected by the rendered opacity mask, excluding its boundary.
Spectral norms are bounded away from zero to keep the cosine calculation stable.
We also penalize errors in the uncorrected prediction through $\lambda_{\mathrm{raw}}\mathcal L_{\mathrm{raw}}(\hat{\mathbf I}_{\mathrm{obs}})$, encouraging the core model to match the measurements without relying on image correction. $\lambda_{\mathrm{raw}}$ sets this penalty's strength.
Regularizers and auxiliary terms are specified in the supplement.

\subsection{Spectral-evidence-guided topology}
\label{sec:topology}

Gaussian growth should respond to persistent spectral detail rather than isolated image errors.
We therefore connect multiview evidence, primitive selection and decoder-compatible child initialization.

\textbf{Spectral evidence.}
To identify difficult regions without relying on brightness error alone, we combine complementary spectral and boundary evidence,
\begin{equation}
E_v = E_v^{\mathrm{amp}} + \alpha_r E_v^{\mathrm{rel}}
    + \alpha_s E_v^{\mathrm{shape}} + \alpha_e E_v^{\mathrm{edge}},
\label{eq:topology_evidence}
\end{equation}
where $E_v\in\mathbb R^{H_v\times W_v}$ is a detached evidence map for view $v$, its components measure amplitude error, relative error, spectral-shape disagreement and missing edges, and $\alpha_r,\alpha_s,\alpha_e$ weight the latter three terms.
To keep global intensity scaling and unreliable bands from dominating amplitude evidence, we use
\begin{equation}
E_v^{\mathrm{amp}}(p)=\sum_b r_b^{\mathrm{top}}
\left|\frac{\hat I_{\mathrm{obs},vbp}}{\mu(\hat{\mathbf I}_{\mathrm{obs},v})+\epsilon_\mu}
-\frac{Y_{vbp}}{\mu(\mathbf Y_v)+\epsilon_\mu}\right|,
\label{eq:reliable_topology_error}
\end{equation}
where $\mu$ is the cube mean, $\epsilon_\mu$ stabilizes division and $r_b^{\mathrm{top}}$ is a static mean-normalized reliability prior.
Other component normalizations are in the supplement.
Measuring errors before image correction keeps unresolved scene errors visible during Gaussian growth.

\textbf{Multiview attribution and localized growth.}
To identify which Gaussians need refinement, we sample high-error regions and missed boundaries within their projected footprints across training views.
To account for differing projected footprints, we weight screen-position gradients by their accepted-pixel counts~\cite{pixelgs},
\begin{equation}
g_n=\frac{\sum_{v\in\mathcal V_n}w^{\mathrm{pix}}_{nv}\|\mathbf h_{nv}\|_2}
{\sum_{v\in\mathcal V_n}w^{\mathrm{pix}}_{nv}},\qquad
w^{\mathrm{pix}}_{nv}=\max(c_{nv},1),
\label{eq:pixel_gradient}
\end{equation}
where $\mathcal V_n$ indexes visible observations since the last growth event, $c_{nv}$ counts accepted pixels and $\mathbf h_{nv}=\sum_p\mathbf q_{nvp}$ sums the rasterizer's per-pixel signed gradients.
Opposing pixel gradients can cancel before a Gaussian is selected for growth.
We therefore also accumulate their absolute contributions, using $\|\sum_p|\mathbf q_{nvp}|\|_2$ in the companion statistic $a_n$ with the same view weights.
Gaussians overlapping high-error regions or missed boundaries can qualify for growth at a lower gradient threshold: $L_n^{\mathrm{loc}}=M_n^{\mathrm{loc}}\land[g_n\ge\rho\tau_g]$, where $M_n^{\mathrm{loc}}$ marks this overlap and $0<\rho<1$ lowers the usual threshold $\tau_g$.
Small primitives can add support by cloning, while larger ones can resolve detail by splitting, giving the pre-routing masks
\begin{equation}
\begin{aligned}
C_n &= A_n\land[d_n\le\tau_d]\land\big([g_n\ge\tau_g]\lor L_n^{\mathrm{loc}}\big),\\
S_n &= A_n\land[d_n>\tau_d]\land\big([a_n\ge\tau_a]\lor D_n\lor L_n^{\mathrm{loc}}\big),
\end{aligned}
\label{eq:clone_split_eligibility}
\end{equation}
where $C_n,S_n$ admit clones and splits, $A_n$ requires sampled support, $d_n$ is the largest scale, $\tau_d$ separates sizes, $\tau_a$ thresholds absolute gradients, and $D_n$ is an absolute-gradient test with a quantile set by the ordinary candidate fraction.
Brackets are predicates combined by Boolean AND/OR.
To allocate the bounded growth budget to supported errors, we rank admitted candidates by
\begin{equation}
Q_n=g_n+\gamma_a\bar a_n+i_n+\gamma_e\varepsilon_n^{\mathrm{img}}
       +\gamma_p\bar p_n+\gamma_b\bar b_n,
\label{eq:growth_priority}
\end{equation}
where $i_n$ is raw support importance, $\bar a_n,\varepsilon_n^{\mathrm{img}},\bar p_n,\bar b_n$ are normalized absolute gradient, image error, pixel support and boundary support, and the $\gamma$ coefficients set their weights.
Separate quotas and addition caps bound growth, with explicit clone-to-split conversion after initial size admission.

\textbf{Feature-confirmed residual repair.}
Raw amplitude error cannot distinguish a missing material feature from a noisy dark band.
The later phase therefore also compares centered log spectra, local-continuum-normalized signatures and adjacent-band log slopes, together with angular and boundary evidence.
These detached feature maps are reliability/noise weighted on valid unsaturated bands, normalized and restricted to hard-residual pixels.
To reserve repair for corroborated spectral detail rather than isolated residuals, we require feature strength, repeated support and boundary or spectral demand,
\begin{equation}
\begin{aligned}
M_n^{\mathrm{res}}={}&A_n\land[\bar F_n\ge\tau_F]\land[s_n\ge s_{\min}]\land[v_n\ge v_{\min}]\\
&\land\big([\bar b_n\ge\tau_b]\lor[\bar r_n\ge\tau_r]\big),
\end{aligned}
\label{eq:residual_admission}
\end{equation}
where $\bar F_n$ is the parent's normalized feature score, $s_n,v_n$ count sample and view support, $\bar r_n$ is normalized signed-residual magnitude and the thresholds set the corresponding admission cutoffs.
The highest-ranked parents produce smaller retained-parent children~\cite{resgs} under a separate repair budget.

\textbf{Decoder-aware spectral birth.}
To help each new child address the spectral error that triggered its creation, we initialize its code to approximate the missing spectral contribution.
To this end, we aggregate signed measurement errors into $\mathbf b_n=\mathcal U_n(\{\mathbf Y_v-\hat{\mathbf I}_{\mathrm{obs},v}\}_v)$, where $\mathcal U_n$ bins, normalizes and interpolates footprint residuals across scoring views.
We bound this proposal in DC units as $\mathbf t_n^{\mathrm{init}}=a_{\mathrm{birth}}m_n\mathbf b_n/Y_{00}$, where $a_{\mathrm{birth}}$ caps amplitude, $m_n$ is normalized residual magnitude and $Y_{00}$ converts to DC units.
To express the proposal in the learned code coordinates, we project through the active decoder,
\begin{equation}
\delta\mathbf{z}_n = \operatorname*{arg\,min}_{\mathbf{u}}
\left\|\mathbf{D}_{\mathrm{dc}}\mathbf{u}
-\mathbf t_n^{\mathrm{init}}\right\|_2^2
+\xi\|\mathbf{u}\|_2^2,
\label{eq:spectral_birth}
\end{equation}
where $\mathbf D_{\mathrm{dc}}\in\mathbb R^{C\times D}$ is the active DC basis, $\mathbf u$ is a trial code update and $\xi$ controls ridge regularization.
After bounding the projected update, the child starts from $\mathbf{z}_{\mathrm{parent}}+\delta\mathbf{z}_n$ and inherits its parent's directional appearance.
Its subsequent fit is evaluated through the complete forward model.

\subsection{Correction-guided reconstruction}
\label{sec:lsst}

We correct remaining image errors without adding Gaussians, then use correction demand to regularize Gaussians in sparse-view training.

\textbf{Scene-conditioned corrector.}
A spectral transformer~\cite{lsst2026} processes the core prediction with rendered depth and normal maps. Gradients do not pass through these maps.
Local convolutions model spatial structure. Grouped channel attention models spectral relationships at a cost which is linear in pixel count.
To limit adjustments, it predicts $\Delta_\psi=a_{\max}\tanh(\mathbf r_\psi)$, where $\mathbf r_\psi$ is the network output and $a_{\max}$ bounds each pixel-band correction in \cref{eq:forward}.
It is zero-initialized, with core and corrected outputs evaluated separately.

\textbf{Correction demand as a scene signal.}
To identify Gaussians that repeatedly need correction, we measure image adjustments over their projected footprints.
We divide the magnitude of $\hat{\mathbf I}_{\mathrm{ref}}-\hat{\mathbf I}_{\mathrm{obs}}$ by estimated training-image noise levels and track a moving average $d_n^{\mathrm{corr}}$ for each Gaussian, without backpropagating through it.
We set $w_n=\epsilon+(1-\epsilon)d_n^{\mathrm{corr}}/\bar d^{\mathrm{corr}}$, where $\bar d^{\mathrm{corr}}$ is the mean demand among observed Gaussians in the current view and $\epsilon$ keeps low-demand Gaussians eligible for dropout.
Unobserved Gaussians use $w_n=1$.
To encourage neighboring Gaussians to explain these regions, we temporarily remove correction-dependent Gaussians more often using dropout~\cite{park2025dropgaussian}:
\begin{equation}
\begin{aligned}
\widetilde{\alpha}_{n} &= \frac{B_{n}\alpha_n}{1-p_{n}},\qquad B_{n}\sim\mathrm{Bernoulli}(1-p_{n}),\\
p_n &= \min(p_{\max},\kappa p_0 w_n),
\end{aligned}
\label{eq:spectral_dropout}
\end{equation}
Here $B_n$ keeps or removes Gaussian $n$, and $\widetilde\alpha_n$ is its training opacity. Division by $1-p_n$ preserves expected opacity.
The cap $p_{\max}$ limits dropout probability. $\kappa$ adjusts the mean visible-Gaussian rate toward target $p_0$.
This mean is approximate. Warmup uses uniform dropout.
Masks reset after each step, and evaluation retains all Gaussians.

\textbf{Band-group variant.}
To vary which spectral bands lose each Gaussian, we also evaluate independent dropout masks for contiguous wavelength groups.
We reassemble the groups before applying $\mathcal S_\theta$, so the sensor model can still mix wavelengths across group boundaries.

\input{tab/main_comparisons}

\subsection{Optimization}
\label{sec:schedule}

We jointly train the Gaussians, spectral bases, appearance residual network and sensor model. Image correction starts after an initial fitting period.
We first grow Gaussians to cover the scene, then add children at confirmed spectral errors, and finally stop growth to refine existing detail:
\begin{equation}
\mathcal G_{t^+}=\begin{cases}
\mathcal D_{\mathrm{cov}}(\mathcal G_t),&t_0\le t<t_{\mathrm c},\\
\mathcal D_{\mathrm{res}}(\mathcal G_t),&t_{\mathrm c}\le t<t_{\mathrm r},\\
\mathcal G_t,&\text{otherwise},
\end{cases}
\label{eq:topology_curriculum}
\end{equation}
Here $\mathcal G_{t^+}$ is the field after a growth event, $\mathcal D_{\mathrm{cov}}$ applies the initial coverage rules, and $\mathcal D_{\mathrm{res}}$ adds residual children.
The steps $t_0,t_{\mathrm c},t_{\mathrm r}$ mark the start of growth, the switch to residual repair and the end of growth.
Gaussian counts change only at growth events. Residual repair has a separate budget and disables ordinary cloning and splitting.
We activate higher SH orders gradually, fitting broad directional variation before finer changes.
To avoid destabilizing the initial fit, the spectral-angle loss weight increases gradually as $\lambda_s(t)=\lambda_s^{\max}\mathrm{clip}_{[0,1]}((t-t_s)/T_s)$, where $t_s$ is the onset, $T_s$ is the ramp duration and $\lambda_s^{\max}$ is the final weight, with a similar increase for the relative-intensity loss (MRAE).
A final fitting stage freezes Gaussian counts, wavelength bases and corrector parameters while reducing Gaussian learning rates to zero on a cosine schedule and increasing spectral-angle and image-structure loss weights.
The sensor and appearance residual network keep their own learning-rate schedules.
Milestones are in the supplement.
Efficient SH summation, decoding spectra in chunks and reusing each angular warp across wavelengths keep full-band training practical.

%% file: fig/method_overview_v3e.tex
\definecolor{oiblue}{HTML}{0072B2}%
\definecolor{oigreen}{HTML}{009E73}%
\definecolor{oiverm}{HTML}{D55E00}%
\definecolor{oigrey}{HTML}{6E6E6E}%
\begin{tikzpicture}[x=1mm, y=1mm, font=\scriptsize,
  inp/.style={draw=oigrey, line width=0.5pt, fill=black!3, rounded corners=1.2mm},
  fwd/.style={draw=oiblue!75!black, line width=0.5pt, fill=oiblue!5, rounded corners=1.2mm},
  opt/.style={draw=oigreen!75!black, line width=0.5pt, fill=oigreen!6, rounded corners=1.2mm},
  trn/.style={draw=oiverm, line width=0.6pt, fill=oiverm!5, rounded corners=1.2mm},
  hd/.style={anchor=north west, inner sep=0pt, font=\footnotesize},
  sub/.style={anchor=north west, inner sep=0pt, font=\scriptsize, text=black!60},
  im/.style={anchor=north west, inner sep=0pt, outer sep=0pt},
  lb/.style={inner sep=0.3pt, font=\scriptsize},
  flow/.style={-{Latex[length=1.6mm,width=1.4mm]}, line width=0.85pt, draw=black!80},
  fb/.style={-{Latex[length=1.7mm,width=1.5mm]}, line width=1.0pt, draw=oiverm},
  sm/.style={-{Latex[length=1.0mm,width=0.9mm]}, line width=0.45pt, draw=black!65},
]
\def\yT{0}\def\yTb{-36}\def\yB{-41}\def\yBb{-63}
\filldraw[inp] (0,\yT) rectangle (22,\yTb);
\filldraw[fwd] (25.5,\yT) rectangle (66,\yTb);
\filldraw[fwd] (69.5,\yT) rectangle (94,\yTb);
\filldraw[fwd] (97.5,\yT) rectangle (135.5,\yTb);
\filldraw[opt] (139,\yT) rectangle (171,\yTb);
\node[hd] at (1.3,-1.2) {\textbf{Input}};
\node[sub] at (1.3,-4.6) {posed captures};
\node[hd] at (26.8,-1.2) {\textbf{3.1}\hspace{1mm}\textbf{Spectral Gaussian field}};
\node[sub] at (26.8,-4.6) {continuous in wavelength $\lambda$};
\node[hd] at (70.8,-1.2) {\textbf{3.2}\hspace{1mm}\textbf{Render}};
\node[sub] at (70.8,-4.6) {full-band splatting};
\node[hd] at (98.8,-1.2) {\textbf{3.3}\hspace{1mm}\textbf{Sensor model} $\mathcal S_\theta$};
\node[sub] at (98.8,-4.6) {scene spectra $\to$ measurement};
\node[hd] at (140.3,-1.2) {\textbf{3.6}\hspace{1mm}\textbf{Corrector}};
\node[sub] at (140.3,-4.6) {optional image refinement};
\node[im] at (2.5,-9.0) {\includegraphics[width=17mm]{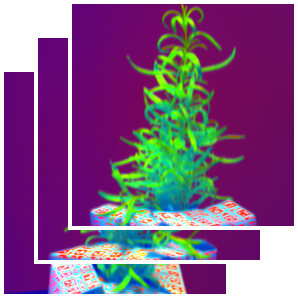}};
\node[lb, anchor=north, align=center] at (11,-27.0) {multi-view\\[-0.3mm] hyperspectral\\[-0.3mm] images $+$ poses};
\node[im] at (35.0,-8.4) {\includegraphics[width=24mm,height=14.2mm,keepaspectratio]{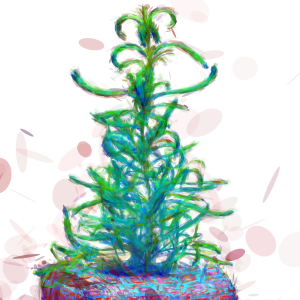}};
\node[lb, anchor=north, align=center] at (47.0,-23.2) {Gaussians, each with its own spectrum};
\node[im] at (27.4,-26.6) {\includegraphics[width=8.6mm,height=8.6mm]{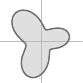}};
\draw[sm] (36.4,-30.9) -- (39.0,-30.9);
\node[im] at (39.2,-26.6) {\includegraphics[width=8.6mm,height=8.6mm]{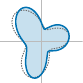}};
\node[lb, anchor=west, align=left] at (48.4,-30.9) {view effects\\[-0.3mm] SH $+$ shared\\[-0.3mm] warp};
\node[im] at (73.6,-8.0) {\includegraphics[width=16mm]{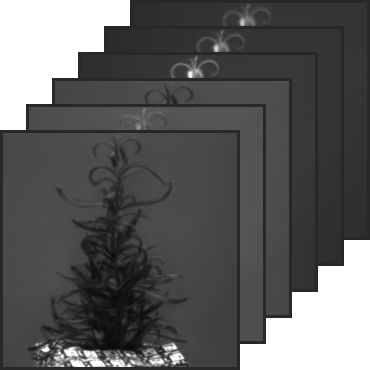}};
\node[lb, anchor=north] at (81.75,-24.0) {spectral cube};
\node[im] at (71.6,-26.6) {\includegraphics[width=6.6mm,height=6.6mm]{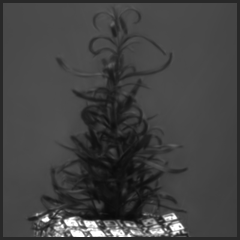}};
\node[im] at (78.95,-26.6) {\includegraphics[width=6.6mm,height=6.6mm]{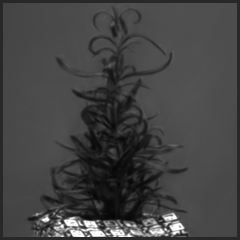}};
\node[im] at (86.3,-26.6) {\includegraphics[width=6.6mm,height=6.6mm]{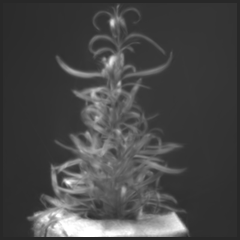}};
\node[lb, anchor=north, font=\tiny] at (74.9,-33.3) {452\,nm};
\node[lb, anchor=north, font=\tiny] at (82.25,-33.3) {649\,nm};
\node[lb, anchor=north, font=\tiny] at (89.6,-33.3) {852\,nm};
\node[im] at (99.0,-8.6) {\includegraphics[width=17mm,height=8.5mm]{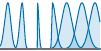}};
\node[lb, anchor=north] at (107.5,-17.4) {response kernels};
\node[im] at (117.6,-9.4) {\includegraphics[width=16.6mm,height=4.2mm]{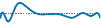}};
\node[lb, anchor=north] at (125.9,-14.0) {smooth gain};
\node[lb, anchor=north] at (125.9,-17.4) {per-band offset};
\node[im] at (99.6,-22.0) {\includegraphics[width=8.5mm,height=8.5mm]{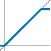}};
\node[lb, anchor=west, align=left] at (108.6,-26.2) {bright\\[-0.3mm] nonlinearity};
\shade[inner color=oiblue!80, outer color=oiblue!0] (123.3,-26.2) circle (2.7);
\node[lb, anchor=west, align=left] at (126.0,-26.2) {grouped\\[-0.3mm] blur};
\node[lb, anchor=north] at (116.5,-31.6) {predicted measurement $\hat{\mathbf I}_{\mathrm{obs}}$};
\node[im] at (140.6,-8.6) {\includegraphics[width=14mm]{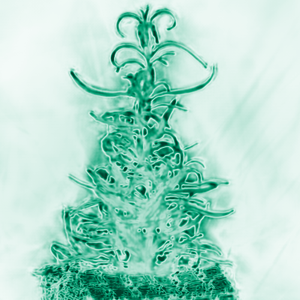}};
\node[im] at (155.6,-8.6) {\includegraphics[width=14mm]{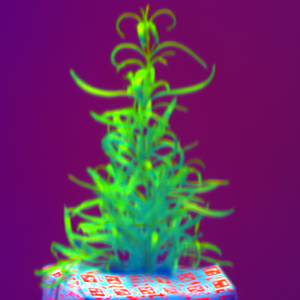}};
\node[lb, anchor=north] at (147.6,-22.8) {correction};
\node[lb, anchor=north] at (162.6,-22.8) {refined $\hat{\mathbf I}_{\mathrm{ref}}$};
\node[lb, anchor=north, align=center] at (155,-27.0) {spectral transformer\\[-0.3mm] amplitude-limited};
\draw[flow] (22,-17.5) -- (25.5,-17.5);
\draw[flow] (66,-17.5) -- (69.5,-17.5);
\draw[flow] (94,-17.5) -- (97.5,-17.5);
\draw[flow] (135.5,-17.5) -- (139,-17.5);
\filldraw[trn] (0,\yB) rectangle (65,\yBb);
\filldraw[trn] (68.5,\yB) rectangle (114.5,-56.6);
\filldraw[trn] (118,\yB) rectangle (171,\yBb);
\node[hd] at (1.3,-42.2) {\textbf{3.5}\hspace{1mm}\textbf{Persistent spectral error $\to$ add Gaussians}};
\node[hd] at (69.8,-42.2) {\textbf{3.6}\hspace{1mm}\textbf{Correction demand $\to$ dropout}};
\node[hd] at (119.3,-42.2) {\textbf{3.4}\hspace{1mm}\textbf{Compare with captures}};
\node[im] at (119.5,-46.4) {\includegraphics[width=10.4mm]{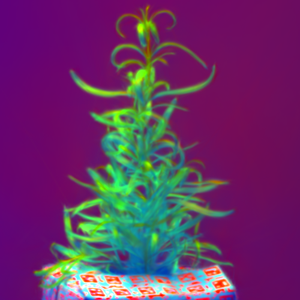}};
\node[im] at (131.0,-46.4) {\includegraphics[width=10.4mm]{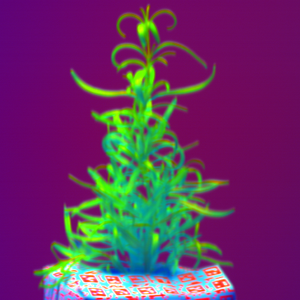}};
\draw[oiblue, line width=1.0pt] (119.6,-58.6) -- (121.6,-58.6);
\node[lb, anchor=west] at (121.8,-58.6) {predicted};
\fill[black] (132.4,-58.6) circle (0.42);
\node[lb, anchor=west] at (133.1,-58.6) {captured};
\node[lb, anchor=north] at (156.25,-57.2) {one pixel};
\node[im] at (143.0,-46.0) {\includegraphics[width=26.5mm,height=10.4mm]{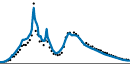}};
\node[lb, anchor=north west] at (119.3,-59.7) {loss: band-balanced L1 $+$ D-SSIM $+$ SAM};
\node[im] at (1.5,-46.2) {\includegraphics[width=11mm]{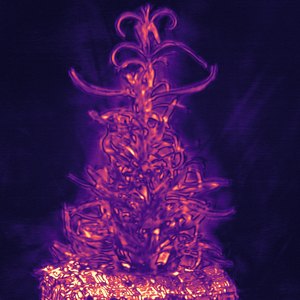}};
\node[lb, anchor=north] at (7.0,-57.9) {error map};
\draw[sm] (13.4,-51.7) -- (16.0,-51.7);
\draw[fill=oiblue!22, draw=oiblue!80!black, line width=0.35pt, rotate around={20:(19.0,-51.7)}] (19.0,-51.7) ellipse (2.6 and 1.4);
\draw[sm] (21.9,-50.6) -- (23.8,-48.9);
\draw[sm] (21.9,-52.8) -- (23.8,-54.4);
\draw[fill=oiblue!22, draw=oiblue!80!black, line width=0.3pt, rotate around={20:(26.2,-48.2)}] (26.2,-48.2) ellipse (1.6 and 0.9);
\draw[fill=oiblue!22, draw=oiblue!80!black, line width=0.3pt, rotate around={20:(25.8,-54.6)}] (25.8,-54.6) ellipse (1.3 and 0.75);
\draw[fill=oiverm!45, draw=oiverm!80!black, line width=0.3pt, rotate around={20:(28.3,-55.5)}] (28.3,-55.5) ellipse (1.1 and 0.65);
\node[lb, anchor=north] at (22.6,-57.4) {clone, split};
\node[im] at (31.0,-46.6) {\includegraphics[width=13mm,height=7mm]{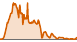}};
\node[lb, anchor=north, align=center] at (37.5,-54.2) {child spectrum\\[-0.3mm] from residual};
\draw[oiverm!60, line width=0.4pt] (46.2,-45.6) -- (46.2,-61.6);
\node[lb, anchor=north west, align=left] at (47.4,-45.4) {schedule (3.7)\\[0.2mm] 1\,\,grow coverage\\[-0.2mm] 2\,\,repair detail\\[-0.2mm] 3\,\,polish};
\node[im] at (70.0,-45.6) {\includegraphics[width=10.4mm]{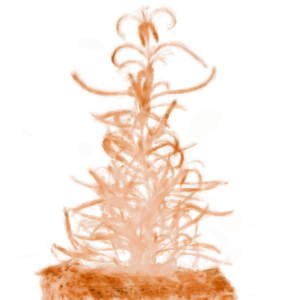}};
\node[lb, anchor=north west, align=left] at (82.2,-46.0) {Gaussians the corrector\\[-0.3mm] leans on are dropped\\[-0.3mm] more often, training only};
\draw[flow] (129.5,\yTb) -- (129.5,\yB) node[lb, midway, right=0.5mm] {$\hat{\mathbf I}_{\mathrm{obs}}$};
\draw[flow] (160.0,\yTb) -- (160.0,\yB) node[lb, midway, right=0.5mm] {$\hat{\mathbf I}_{\mathrm{ref}}$};
\draw[fb] (118,-49.0) -- (114.5,-49.0);
\draw[fb] (118,-60.4) -- (65,-60.4);
\draw[fb] (40.0,\yB) -- (40.0,\yTb) node[lb, midway, right=0.6mm, text=oiverm!90!black] {add Gaussians};
\draw[fb] (81.75,\yB) -- (81.75,\yTb) node[lb, midway, right=0.6mm, text=oiverm!90!black] {drop out Gaussians};
\end{tikzpicture}

%% file: tab/main_comparisons.tex
\begin{table*}[t]
\centering
\small
\setlength{\tabcolsep}{4pt}
\begin{tabular}{@{}lccccc@{\hspace{2.2em}}ccccc@{}}
\toprule
 & \multicolumn{5}{c}{BaySpec average} & \multicolumn{5}{c}{Surface Optics average}\\
Method & PSNR $\uparrow$ & SSIM $\uparrow$ & Cos.-SAM $\downarrow$ & RMSE $\downarrow$ & MRAE $\downarrow$ & PSNR $\uparrow$ & SSIM $\uparrow$ & Cos.-SAM $\downarrow$ & RMSE $\downarrow$ & MRAE $\downarrow$\\
\midrule
\multicolumn{11}{@{}l}{\emph{Neural-field references}}\\
NeRF~\cite{mildenhall2020nerf} & 21.29 & .5155 & .0156 & .1004 & .3942 & 30.50 & .7937 & .0247 & .0643 & .4313\\
TensoRF~\cite{chen2022tensorf} & 23.14 & .5885 & .0143 & .0810 & .2849 & 26.55 & .6753 & .0546 & .1006 & .7800\\
Mip-NeRF~360~\cite{barron2022mipnerf360} & \rankthird{24.94} & \rankthird{.6433} & \rankthird{.0125} & \rankthird{.0683} & \rankthird{.2311} & 24.23 & .5554 & .1097 & .1378 & 1.3819\\
HS-NeRF~\cite{chen2024hsnerf} & 8.77 & .1893 & .0550 & .4245 & 1.3829 & 23.90 & .5350 & .0838 & .1406 & 1.3611\\
UnMix-NeRF~\cite{unmixnerf} & 18.93 & .4995 & .0179 & .1353 & .3874 & 24.49 & .5845 & .0898 & .1295 & 1.1162\\
\midrule
\multicolumn{11}{@{}l}{\emph{Gaussian and spectral-appearance references}}\\
3DGS~\cite{kerbl20233dgs} & 19.26 & .5303 & .0833 & .1522 & .4177 & 32.38 & .8307 & .0182 & .0592 & .3141\\
3DGS-MCMC~\cite{kheradmand2024mcmc} & 16.23 & .4310 & .1686 & .2439 & .6884 & 24.90 & .4517 & .5065 & .1070 & .6949\\
Mip-Splatting~\cite{yu2024mipsplatting} & 19.98 & .5616 & .0405 & .1431 & .3456 & \rankthird{32.57} & \rankthird{.8468} & \rankthird{.0148} & \rankthird{.0575} & .3047\\
Scaffold-GS~\cite{scaffoldgs} & \ranksecond{25.22} & \ranksecond{.6673} & \ranksecond{.0122} & \ranksecond{.0669} & \ranksecond{.2270} & \ranksecond{34.06} & \ranksecond{.8787} & \ranksecond{.0089} & \ranksecond{.0464} & \ranksecond{.2189}\\
HyperGS~\cite{thirgood2025hypergs} & 23.68 & .6184 & .0168 & .0842 & .2667 & 31.04 & .8374 & .0164 & .0662 & \rankthird{.2922}\\
\midrule
\textbf{Ours} & \rankfirst{26.85} & \rankfirst{.6946} & \rankfirst{.0108} & \rankfirst{.0574} & \rankfirst{.2069} & \rankfirst{35.10} & \rankfirst{.8976} & \rankfirst{.0074} & \rankfirst{.0461} & \rankfirst{.1932}\\
\bottomrule
\end{tabular}
\caption{\textbf{Object-region reconstruction.} Scene averages over the object in each held-out view, with full-image scores in the supplement. Red/orange/yellow mark the best/second/third scores.}
\label{tab:main}
\end{table*}

\begin{table}[t]
\centering
\caption{\textbf{Pinecone ablations.} Full-image scores over 36 test views at matched 60k steps. The upper block removes one component from the core and scores its output before image refinement. The lower block trains with and without image refinement. \Cref{tab:main} scores the object region of the refined output, so its values differ from these full-image core scores.}
\label{tab:components}
\small
\setlength{\tabcolsep}{3pt}
\begin{tabular}{@{}lcccc}
\toprule
Configuration & PSNR & SSIM & Cos.-SAM & MRAE\\
 & $\uparrow$ & $\uparrow$ & $\downarrow$ & $\downarrow$\\
\midrule
Full core (no refinement) & 29.09 & .7367 &.03955 & .4004\\
w/o observation model & 28.69 & .7331 & .04001 & .3979\\
w/o spectral topology & 28.85 & .7341 & .03951 & .3996\\
w/o angular warp & 28.96 & .7360 & .03961 & .3976\\
Independent warp per band & 29.00 & .7356 & .03963 & .4012 \\
w/o spec.residual births & 28.98 & .7350 & .03969 & .4017 \\
\midrule
Core-only fit & 29.05 & .7363 & .03948 & .4082\\
Joint fit, core output & 28.77 & .7299 & .04087 & .4073\\
Joint fit, refined output & 29.37 &.7404 & .03907 & .3878\\
\bottomrule
\end{tabular}
\end{table}

%% file: sec/5_results.tex
\section{Experiments}
\label{sec:results}

\subsection{Experimental setup}
\label{sec:protocol}

We evaluate HyperSense-GS on the three BaySpec and four Surface Optics scenes from the hyperspectral novel-view benchmark~\cite{chen2024hsnerf,thirgood2025hypergs}.
Their 141 and 128 bands span 401--1087 and 371--1044\,nm at about 5\,nm spacing, and their very different view counts test both dense and sparse coverage.
We hold out every tenth view in sorted COLMAP order and use native-resolution images throughout, including $640\times512$ BaySpec images.

We compare against neural-field and spectral Gaussian baselines using the same held-out views and measurement targets.
We adapt 3DGS, 3DGS-MCMC and Mip-Splatting to store a spectrum per Gaussian, and Scaffold-GS to predict one per anchor offset. Other relevant baselines (MS-Splatting, DD-HGS, and BRF-GS) could not be evaluated due to a lack of public codebases.
PSNR and SSIM are averaged over bands, RMSE is computed over the full cube, and cosine-SAM measures the per-pixel spectral direction error.
We score the object region of each view, with Segment Anything~\cite{kirillov2023sam} masks on BaySpec and the released Surface Optics masks, since the backgrounds are sensor noise and a white fill. Full-image scores are in the supplement.
Ablations compare matched 60k-step fits.
Baseline settings, checkpoints and details of why recomputed scores differ from historical HyperGS metrics are in the supplement.

\input{fig/results_qualitative}

\subsection{Hyperspectral novel-view reconstruction}
\label{sec:comparison}

\textbf{Dense BaySpec captures.}
Dense views help constrain scene structure without making every band equally reliable.
On Pinecone, aligned neighboring captures agree on broad structure but disagree on fine detail, especially at the ends of the measured spectrum (supplement).
HyperSense-GS uses band-balanced supervision to fit its appearance in those bands, while reliability weighting limits how strongly uncertain residuals drive new Gaussian births.
Its core already improves spatial and angular fidelity over HyperGS on Pinecone, before image refinement.

Refinement further improves held-out image fidelity on Pinecone, Caladium and Anacampseros in the matched-endpoint comparisons in the supplement.
On Pinecone, refinement reduces broad appearance errors much more than fine-scale errors.
The Caladium panel in \cref{fig:results_qualitative} shows our error stays low across the leaf where the baselines miss-estimate intensity.

\textbf{Sparse Surface Optics captures.}
On Rosemary and Origami, gains over HyperGS and NeRF, respectively, include better spectral agreement as well as intensity accuracy.
On Rosemary, Mip-Splatting is a strong spatial baseline, but our reconstruction still has lower spectral-angle error.
Increasing uniform dropout on Rosemary worsens both spatial and spectral-angle accuracy with the corrector schedule held fixed.
On Pinecone with every fourth band dropped (Fig. 1), our direct query reaches 27.6 dB on the dropped bands, above HyperGS at 26.6 dB and interpolated 3DGS at 24.2 dB, and level with interpolated Scaffold-GS at 27.6 dB.

On Basil, HyperSense-GS improves image structure, intensity agreement and cosine-SAM over HyperGS.
The leaf crop in \cref{fig:results_qualitative} shows sharper stems and leaf edges and smaller spectral residuals at the marked spots.
Across both sensors, HyperSense-GS ranks first on every metric in \cref{tab:main}. It leads the next-best method, Scaffold-GS, by 1.63\,dB on BaySpec and 1.04\,dB on Surface Optics, with 11\% and 17\% lower cosine-SAM.
At a matched rate, sensor-aware and uniform dropout reach similar accuracy (supplement).

\textbf{Withheld wavelengths.}
Because each Gaussian stores a continuous spectrum, our field can also be used to infer bands that were withheld during training.
With 680--717\,nm withheld on Rosemary, our direct query reaches 36.3\,dB, against at most 28.6\,dB for any baseline (supplement).

\subsection{Ablation Study}
\label{sec:ablations}

Removing the observation model degrades spatial image fidelity and spectral direction together (\cref{tab:components}).
Fixed-support polish can only partly mitigate this.

Removing the warp weakens the fit, while independent per-band warps add no accuracy over the shared warp.

Gaussian growth mainly improves spatial fidelity before image correction, with cosine-SAM nearly unchanged, so allocation complements spectral fitting.
Removing residual children has little effect, and on Pinecone late births add only a small fraction of the final Gaussians.

Image correction improves spatial fidelity more than spectral angle, and LSST outperforms CNN and MLP correctors on Rosemary at the same endpoint.
On Pinecone it mainly reduces broad spatial errors (supplement).
The gain relies on keeping the corrector at inference, as the jointly fitted core alone scores 0.28\,dB below the core-only fit.

%% file: fig/results_qualitative.tex
\begin{figure*}[t]
\centering
\includegraphics[width=\textwidth]{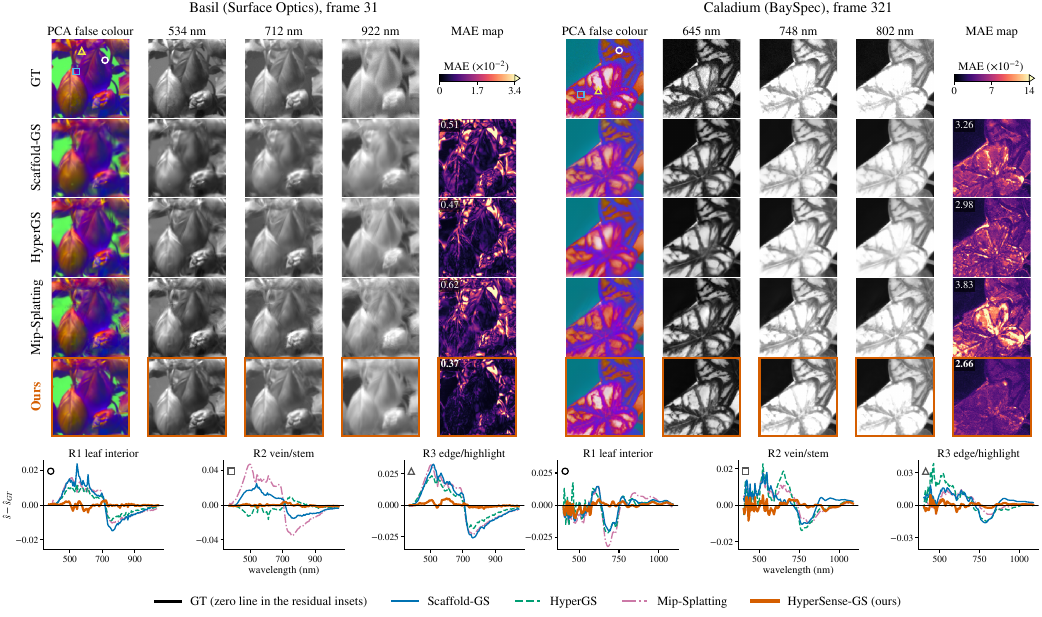}
\caption{\textbf{Basil and Caladium comparisons.} Crops show PCA colour on a common GT-fitted basis, three bands and per-pixel mean absolute error (MAE) over all bands, with full-view MAE in units of $10^{-2}$. Insets show spectral residuals at the marked spots.}
\label{fig:results_qualitative}
\end{figure*}

%% file: sec/6_conclusion.tex
\section{Conclusion}
\label{sec:conclusion}

HyperSense-GS jointly models spectral scene appearance, geometry and residual sensor response.
Accounting for measurement effects during fitting and growth improves hyperspectral reconstruction, with further gains from image correction, and the fitted response acts as an effective residual calibration learned without laboratory measurements.
We hope that reducing the need for costly calibration will lower the barrier to entry for hyperspectral scene modelling.
Because each Gaussian stores a continuous spectrum, the same field can be queried at wavelengths absent from training, and future work could adapt the spectral basis to narrow features and extend the observation model to depth-dependent chromatic blur.